\documentclass[11pt]{article}
\usepackage{microtype}
\usepackage{setspace}
\usepackage{hyperref} 
\usepackage{arxiv}
\usepackage{subcaption}
\usepackage[utf8]{inputenc} % allow utf-8 input
\usepackage[T1]{fontenc}    % use 8-bit T1 fonts
\usepackage{url}            % simple URL typesetting
\usepackage{booktabs}       % professional-quality tables
\usepackage{amsfonts}       % blackboard math symbols
\usepackage{nicefrac}       % compact symbols for 1/2, etc.
\usepackage{microtype}      % microtypography
\usepackage{lipsum}         % Can be removed after putting your text content
\usepackage{graphicx}
\usepackage{cite}
\usepackage{doi}
\usepackage{amsmath,amssymb,amsfonts}
\usepackage{algorithmic}
\usepackage{graphicx}
\usepackage{textcomp}
\usepackage{xcolor}
\def\BibTeX{{\rm B\kern-.05em{\sc i\kern-.025em b}\kern-.08emT\kern-.1667em\lower.7ex\hbox{E}\kern-.125emX}}

\usepackage{booktabs} % For formal tables
\usepackage{graphicx}
\usepackage{epstopdf}
\usepackage{url}
\usepackage{algorithmic}
\usepackage{caption}
\usepackage{amssymb}
\usepackage{amsfonts}
\usepackage{float}
\usepackage{bm}
\usepackage{dsfont}
\usepackage[T1]{fontenc}
\usepackage[left,modulo]{lineno}
\usepackage[ruled, vlined, linesnumbered, longend]{algorithm2e}
\usepackage{psfrag}
\usepackage{fancyhdr}
\usepackage[english]{babel}
\usepackage{ifpdf}
\usepackage{cleveref} 
\usepackage{textcomp}
\usepackage{tikz}
\usepackage{tikz-inet}
\usetikzlibrary{calc,shapes.geometric}
\usetikzlibrary{shapes,snakes,arrows,automata} 
\usetikzlibrary{patterns}
\usepackage{multirow}
\usepackage{multicol}
\usepackage{authblk}
\usepackage{booktabs}
\usepackage{import}
\usepackage{subcaption}
\usepackage{multirow}
\usepackage{enumitem}
\usepackage{makecell}

\renewcommand{\headeright}{}
\renewcommand{\undertitle}{}

\newcommand{\R}{\mathbb{R}}

\newcommand{\errorMSE}{\mathcal{E}_{\text{MSE}}} % Test evaluation metrics
\newcommand{\errorSF}{\mathcal{E}_{\text{SF}}} % Solidification front metric
\newcommand{\errorWSF}{\mathcal{E}_{\text{WSF}}} % Weighted Solidification font.
\newcommand{\errorNonSF}{\mathcal{E}_{\text{Non-SF}}} % Solidification front metric

\begin{document}
%

% paper title
%\title{Fast unsupervised distribution shift detection system based on self-organizing clustering}
%
% \footnotesize{(Accepted in IJCNN'2025, Wokshop: AI for a Cooler Planet: Tackling Environmental Challenges with Neural Networks)}
%\title{AutoGluonTS for Seasonal Extreme and Average Temperature Forecasting: A 90-Day Case Study}

%\title{Multi‑Stage Recurrent Convolutional Models for Fast Prediction of Microstructure Evolution in Metal Additive Manufacturing}
\title{Recurrent Neural Network Architectures for Predicting Microstructure Evolution in Laser-Based Additive Manufacturing}

%
%\title{Seasonal Extreme Maximal Temperature forecast \\ with the AutoGluonTS modern AutoML tool}
%
%\date{September 9, 1985}	% Here you can change the date presented in the paper title
%\date{} 					% Or removing it
%
\newbox{\orcid}\sbox{\orcid}
{\includegraphics[scale=0.06]{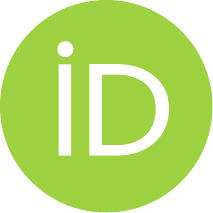}} 
%author{Anonymous}
%\author{\IEEEauthorblockN{
%\IEEEauthorrefmark{1},
%Guillermo Pereira\IEEEauthorrefmark{1},
%Diego Kiedanski\IEEEauthorrefmark{1},
%Soledad Collazo\IEEEauthorrefmark{2}\IEEEauthorrefmark{3}\\
%Sebasti\'an Basterrech\IEEEauthorrefmark{4} and
%Gerardo Rubino\IEEEauthorrefmark{5}}
%\IEEEauthorblockA{\IEEEauthorrefmark{1}Facultad de Ingenier\'{\i}a, Universidad de la Rep\'ublica, Montevideo, Uruguay\\
%\IEEEauthorrefmark{2}Departamento de Física de la Tierra y Astrofísica, 
%Facultad de Ciencias Físicas\\
%Universidad Complutense de Madrid, Madrid, Spain\\
%\IEEEauthorrefmark{3}Faculty of Exact and Natural Sciences, UBA, Buenos Aires, Argentina\\
%\IEEEauthorrefmark{4}DTU-Compute, Technical University of Denmark, Kongens Lyngby, Denmark\\
%\IEEEauthorrefmark{5}INRIA, Rennes, Francia}
%Emails: \texttt{prbocca@fing.edu.uy},\texttt{\{guillermopereira495,dkiedanski\}@gmail.com}\\
%\texttt{scollazo@ucm.es}, \texttt{sebbas@dtu.dk}, \texttt{gerardo.rubino@inria.fr}
%}
%
%\renewcommand\textsuperscript[1]{}
 % ORCID: 0000-0002-9172-0155 (SB),  0000-0002-2254-7846 (DA) and 0000-0002-1142-0989 (SM).
\author{
\parbox{\textwidth}{
  \href{0009-0009-8450-0830}{\includegraphics[scale=0.08]{orcid.pdf}}\hspace{1mm}Mads Sørensen, \href{0009-0003-8580-5560}{\includegraphics[scale=0.08]{orcid.pdf}}\hspace{1mm}Eva Fasting Narvestad, 
    \href{https://orcid.org/0000-0002-9172-0155}{ \includegraphics[scale=0.08]{orcid.pdf}}Sebasti\'an Basterrech, 
   \href{https://orcid.org/0000-0002-1142-0989}{ \includegraphics[scale=0.08]{orcid.pdf}}Sankhya Mohanty\\
  {Department of Civil and Mechanical Engineering\\
  Technical University of Denmark,  Kongens Lyngby, Denmark}\\
  Emails: \texttt{s215805@dtu.dk}, \texttt{s250062@dtu.dk}, \texttt{sebbas@dtu.dk},
  \texttt{samoh@dtu.dk}
}}

% Uncomment to remove the date
\date{}
% Uncomment to override  the `A preprint' in the header

%\renewcommand{\undertitle}{(Revised version of accepted manuscript at {IJCNN'2024})}
\renewcommand{\shorttitle}{RNN Architectures for Predicting Microstructure Evolution in Laser-Based AM}

%{Multi‑Stage Recurrent Convolutional Models for Fast Prediction of Microstructure Evolution in Metal Additive Manufacturing}

%Recurrent Neural Network Architectures for Predicting Thermal Conditions and Microstructure Evolution in Laser-Based Additive Manufacturing 
%MS267 - Deep and Machine Learning Methodology in the Context of Application to Computational Mechanics
%%% Add PDF metadata to help others organize their library
%%% Once the PDF is generated, you can check the metadata with
%%% $ pdfinfo template.pdf
%\hypersetup{
%pdftitle={Evolutionary Echo State Network: evolving reservoirs in the Fourier space},
%pdfsubject={cs.NE,cs.AI,cs.LG},
%pdfauthor={Sebasti\'an Basterrech, Gerardo Rubino},
%pdfkeywords={Recurrent Neural Networks, Echo State Networks, Genetic Algorithms, Reservoir Computing, Fourier Transform},
%}

\maketitle
\begingroup \renewcommand{\thefootnote}{} \footnotetext{A version of this work was presented at the ECCOMAS Congress 2026, Munich, Germany, as part of the minisymposium ``Deep and Machine Learning Methodology in the Context of Applications to Computational Mechanics''~\cite{Basterrech2026Eccomas}.} \endgroup
\begin{abstract}
Modeling the microstructure evolution in Additive Manufacturing (AM) processes remains challenging, computationally expensive, and difficult to scale. Nonetheless, feed-forward model based online optimization/control of the AM process, especially those deployable through edge computing, necessitates development of microstructure predictive models with a low computational time. Surrogate models based on advanced neural networks offer a potential solution.
%
%Previous work has been mainly based on statistics and machine learning tools for modeling shapes and spatial correlations.
%
Correspondingly, we formulated the microstructure prediction problem with emphasis on the spatiotemporal characteristics of the microstructure evolution. 
A multi-stage framework, composed of a U-Net encoder--decoder and a recurrent convolutional architecture, is introduced to capture both the spatial and the temporal correlations. 
The spatiotemporal module was analyzed with two widely used networks: Convolutional LSTM (ConvLSTM) and Predictive Recurrent Neural Network (PredRNN).
The models were trained on a large synthetic dataset of  microstructure evolution generated through calibated multiphysics simulations of the investigated laser-based AM process.
The results show good accuracy for one-step ahead prediction of microstructure evolution, indicating the application potential of recurrent convolutional architectures for microstructure evolution modeling for online process optimization/control. 
Overall, recurrent neural architectures can be used efficiently for this task and can contribute to the progress of AM.
\end{abstract}
\keywords{Additive Manufacturing, Microstructure Evolution, RNNs, ConvLSTM, PredRNN, U-Net}
\newpage
\section{Introduction}\label{s:intro}
%        %%%%%%%%%%%%
%
%\msb{Sankhya: pls to check the first motivation paragraph.}
%
% I took the next text from the page we made for the project 25.
Additive Manufacturing (AM) technology is suitable for manufacturing high-performance and customized products, as it offers advantages such as increased flexibility for designing complex geometries and higher local property control~\cite{Chen2024}.
However, the scalability of AM processes, specifically metal AM processes such as laser powder bed fusion, faces challenges due to its high sensitivity to the process parameters and the material variability~\cite{Bayat2023}.
The instability in the process parameters and the variability in local (raw) material properties can cause small variations in the physical phenomena (e.g. melting and resolidification) governing the microstructure formation, which can accumulate during the manufacturing to significantly modify the final microstructure and the final  mechanical properties of the product. Predicting the evolution of the local microstructures during AM is thus critical for optimizing the material properties and ensuring process reliability~\cite{Moshiri2020}. 
%
%During laser-based AM, a high-energy moving laser beam locally melts the metal powder, forming a dynamic melt pool that evolves as the laser moves across the surface. The temporal behaviour of the moving meltpool influences the type and characteristics of the microstructure formed in the resolidified regions~\cite{Klingaa2021}.
During laser-based AM, a high-energy moving laser beam locally melts the metal powder, forming a dynamic melt pool that evolves as the laser moves across the surface. The temporal behaviour of the moving melt pool influences the type and characteristics of the microstructure formed in the resolidified regions.
Further, the new microstructure in the resolidified zone depends heavily on the existing microstructure at the edge of the melt pool~\cite{Bayat2023}.
%\msb {Add reference \href{https://doi.org/10.1016/j.pmatsci.2023.101129}{10.1016/j.pmatsci.2023.101129} }
%
Therefore, it is crucial to develop computational frameworks that account for both the temperature and pre-existing microstructures, to be able to accuractely predict microstructure characteristics such as melt pool region size, porosity, and crystallographic texture~\cite{Chen2024}.
Classic numerical modeling tools deployed for simulating the thermo-microstructural evolution metal AM processes include Phase Field (PF) and Finite Element Models (FEM) - however, these methods are computationally expensive (both with respect to time and resources)~\cite{Tang2023}.
Hence, there remains a strong motivation to develop reliable and efficient surrogate models capable of precisely describing the microstructure evolution in a computationally efficient manner.

%
%A strong causal process-microstructure-mechanical property relationship dominates the production, introducing spatial heterogeneity in the properties of the manufactured part.
%
%This motivates development of computational tools for predicting such properties (e.g. the local crystallographic texture) that can tackle the  ultra-high speeds and extremely fine spatial scales associated with metal AM~\cite{Chen2024}.
%
%We have a large dataset of simulation data from steel 3D printing processes, generated in a wide range of printing parameters.  
%
% These simulations capture the formation and movement of the liquid pool generated by the laser, as well as the spatial progression of unprocessed and processed regions. 

Neural networks (NNs) have increasingly been studied as data-driven tools to complement traditional computational mechanics~\cite{Pawlik2025}. 
Recent studies explored NN-based surrogate models for predicting microstructure evolution in AM~\cite{Tang2023}. 
Surrogate models that map high-dimensional microstructure outputs to a low-dimensional latent space have been used to accelerate phase-field and thermal simulations, allowing fast prediction of microstructure images from process parameters~\cite{Senthilnathan2025,Hu2025}. 
Convolutional Neural Networks (CNNs) combined with neural operators were employed to learn the dynamics of the Cahn–Hilliard equation without the need to  use PDE solvers, reducing  computational cost compared to classical solvers~\cite{Oommen2022}. 
Data-driven surrogates trained directly on phase-field trajectories to predict microstructure evolution over time have also been explored~\cite{Peivaste2022}, as well as surrogate models using CNN and encoder--decoder U-Net style architectures to predict three-dimensional microstructures in metal AM~\cite{Choi2024}. 
%

%%%%%%%%%%%%
CNNs are one of the most commonly used deep learning architectures for classifying spatial data such as images, videos, and physical fields~\cite{Schmidhuber2015, Younesi2024}.
Recurrent neural architectures have achieved significant success in learning problems with time series and sequential data~\cite{Schmidhuber2015,Basterrech2023,Wang2021}.
Among recurrent architectures, the Long Short‑Term Memory (LSTM) model, which incorporates gating units, is widely used due to the regulation of memory flow and the mitigation of exploding-vanishing gradient problem in the training process~\cite{Basterrech2023,Schmidhuber2015}.
Several recurrent neural architectures have been developed to combine the spatial and temporal correlations~\cite{Wang2021}.
The methods differ in how convolutional transformations are coupled with gating mechanisms.
Approaches such as Long-
Term Recurrent Convolutional Networks (LRCN) summarize spatial feature maps before processing  temporal dependencies~\cite{Donahue2015}, whereas models like Convolutional LSTM network (ConvLSTM)~\cite{Shi2015} and Predictive Recurrent Neural Network (PredRNN)~\cite{Wang2017} have a different design that preserves spatial information within the recurrent components.

Despite the progress achieved in previous work applying predictive modeling to microstructure evolution, to the best of our knowledge, previous studies have used machine learning tools, e.g., auto-encoders and convolutions, without considering the power of recurrences in the neural architectures.
Probably, the most similar work to the current contribution is~\cite{Peivaste2022}, where the authors use a U-Net encoder-decoder architecture to predict the entire microstructure sequence.
%include feed back in the model. 
%
An autoregressive spatiotemporal prediction was applied, where the predicted value was fed back into the U-Net autoencoder. 
However, the U-Net model itself did not include any  gated mechanisms.
%

%Got it! \msb{(the paragraph below and the bulleted list contain similar info... i suggesting merging and keeping only one combined text)}
Our initial empirical exploration revealed that the problem of local microstructure evolution prediction for metal AM is dominated by a spatial  correlation rather than the temporal dynamics, as would commonly be expected in  traditional manufacturing processes such as casting or forming~\cite{Liu2019}.
%\msb{\href{https://doi.org/10.1016/j.mtla.2019.100365}{https://doi.org/10.1016/j.mtla.2019.100365} }. 
%
This observation motivated us to explore the modeling capacity of ConvLSTM and PredRNN architectures. 
In these models the spatial and temporal information are combined within the same recurrent structure, rather than using models like LRCN that  process temporal dependencies employing independent LSTM blocks.
%
%
%In addition, we empirically evaluated the impact of reducing the input space using a U-Net architecture prior to the spatiotemporal modeling. 
%
%
%
The main contributions of this work can be summarized as follows:
\begin{itemize}
\item[(i)] 
%This paper devises a new modeling framework that is fully based in a spatiotemporal modeling.... 
This work proposes a novel surrogate framework that combines U-Net architecture with recurrent CNNs for modeling microstructure evolution for the metal AM processes. 
The proposed multi-stage framework devises a novel strategy to handle the spatiotemporal correlations in the grain shape changes  driven by the local thermal gradients.
%The modeling is also innovative in the sense that we specify the problem fully based in the spatiotemporal modeling. 
We compare the recurrent architectures with feedforward models used in similar predictive tasks, including  multilayer perceptrons (MLP) and a hybrid (U-Net) MLP model.
\item[(ii)] We empirically show the positive impact of reducing spatial complexity by applying a U-Net encoder to significantly decrease the input space dimensionality, before the recurrent convolutional network. 
We compare different encoder architectures, and their impact over three types of networks: MLP, ConvLSTM and PredRNN.
\end{itemize}

The rest of this paper is organized as follow. In section~\ref{s:preliminaries}, we introduce background related to laser based AM and crystallographic visualizations, as well as the specification of the problem and previous work on NNs for solving spatiotemporal tasks.
Next, we describe the created synthetic data in Section~\ref{sec:matandmet}, including a brief description of the encoder--decoder network and the evaluation metrics. In addition, it presents the model architectures and experimental setup.
Experimental results are described in Section~\ref{sec:results}.
Lessons learned are discussed in Section~\ref{sec:discussion}.
In Section~\ref{sec:conclusions}, we conclude this paper with a discussion and an outlook on future work.
%Two, three lines about experiments.
%The list of contributions of this work are outlined below: (i)~....., and (ii)~.......
%
%These contributions are particularly significant to ....
%
%        %%%%%%%%%%%%
\section{Preliminaries and problem definition}\label{s:preliminaries}
%        %%%%%%%%%%%%

\subsection{Specification of the problem}
%Describe the effect of the melt pool in laser based additive manufacturing.
% Describe the Inverse Pole Figure (IPF) add citations.
\noindent \textbf{Characterization of microstructure evolution using texture maps.} The Electron Backscatter Diffraction~(EBSD) is a widely used method in material science for characterizing the microstructure features of polycrystalline materials such as metal and ceramics.
A typical polycrystalline metallic microstructure image acquired through EBSD shows a non-uniform tesellated pattern, with each tile called as "grains". Each grain is characterized by multiple features such as grain size, type of boundaries, a specific crystallographic orientation, etc.
A common visualization technique to represent the crystallographic orientation of each grain is through the Inverse Pole Figures~(IPF) maps, wherein a color map indicates the corresponding specific grain orientation. This is a standard approach to represent the texture of the material, visualize grain orientation distributions, and analyze microstructural features for metal AM~\cite{Liu2026}. %\msb{\href{https://doi.org/10.1016/j.jmrt.2025.01.247}{https://doi.org/10.1016/j.jmrt.2025.01.247} }.
Numerical multiphysics modeling methods for metal AM microstructure prediction, including the FEM-PF simulations used in our experiments, are able to predict the size and type of grains with high accuracy as well as estimate the representative microstructural texture characteristics (visualized through local crystallographic orientation maps) that emerge over time as the laser scan across the material surface.
Then, the data comprises of 3D spatial location of each voxel, its temperature and the information derived from the crystallographic orientation maps.

\noindent\textbf{Microstructure visualization.}
The microstructure predictions are visualized using the standard IPF-based graphical representation~\cite{Senthilnathan2025}, which maps crystallographic orientations to colors based on the orientation of each grain relative to a chosen sample reference direction.
The IPF representation encodes the three-dimensional crystal orientation as a point within the stereographic triangle of the material's crystal symmetry.
Each vertex corresponds to a primary crystallographic direction: $\langle 001 \rangle$, $\langle 101 \rangle$, and $\langle 111 \rangle$, which are assigned to red, green, and blue color channels, respectively.
Intermediate orientations produce blended colors according to their proximity to these principal directions within the stereographic projection.
For visualization purposes, we display only the IPF-X triplet (channels~0 -- 2), which represents grain orientations relative to the $x$-axis (the laser scanning direction).
This reference direction is chosen because the thermal gradients are predominantly aligned with the scan direction, making IPF-X the most informative view for analyzing grain growth during solidification.
Since each IPF channel is normalized to the range~$[0,1]$ during preprocessing, the triplet can be directly interpreted as RGB color values, where red indicates grains with~$\langle 001 \rangle$ directions aligned with the scan axis, green indicates~$\langle 101 \rangle$ alignment, and blue indicates~$\langle 111 \rangle$ alignment.

\noindent \textbf{Reduction of spatiotemporal complexity.}
Since the most relevant changes in the surface occur due to temperature variations, which happen around the region where the laser is scanning, using the full 3D representation at each time~$t$ as input to the NN introduces a large amount of redundant information and is computationally challenging.
Therefore, we reduce the spatial complexity to 2D planar slices that are used as input to the network~\cite{Kumar2024}.
In the simulations, the laser scans along the~$x$-direction (track direction), therefore, the most relevant variations of the melt pool region are contained in the cross-section $(x,z)$~\cite{Khairallah2016}.
Contrary, the cross-section~$(y,z)$, obtained by  fixing the coordinate along  the $x$-axis, shows weaker thermal gradient and less variation in the melt pool dynamics, and it provides limited additional information across time. Let $N_{\perp}$ denote the number of~$(x,z)$ perpendicular cross section samples, obtained by slicing the volume at the discrete points along the $y$-axis.

In addition to the spatial reduction, as is common practice, we transform a long sequence into fixed-length time windows.
%
%we reduce the temporal complexity by constructing temporal sequences using a sliding window.
%
Instead of providing the full sequence of $T$ timesteps as input to the model, we consider windows of length $J$,
%$\{t, t+1, \ldots, t+J-1\}$,
which are shifted with stride~1 along the temporal axis.
Therefore, for a fixed planar slice, this yields
\(
N_J = T - J + 1
\)
temporal samples.
Each sample therefore consists of a sequence of $J$ consecutive $(x,z)$ slices, which are used to predict the subsequent state.
This procedure reduces the temporal dimensionality from $T$ to $J$ {per spatial point}, while increasing the number of training samples and preserving local temporal dynamics.
The total number of samples obtained, for each planar slice for each temporal window, is then given by $N=N_J N_{\perp}$.

\noindent\textbf{Mathematical formulation.}
%~\\
%We start by fixing the additional notation. 
%
Each 2D planar slice has dimension~$D\times H$, where~$D$ denotes the depth of the scanning along the track direction~($x$-axis) and~$H$ denotes the height along the~$z$-axis.
In addition, let~$F$ be the number of feature channels including the IPF features (the crystallographic directions) and the temperature.
We represent the spatial structure in a tensor, ~$\R^{D\times H \times F}$, that contains the spatial information of each data point in each 2D planar slice.
Although the planar slices extracted from the 3D volume using the perpendicular axis~($y$-axis) of the cross-section~($x$,$z$) are not statistically independent, we treat them as independent samples during the learning procedure.
This is a common simplification in deep learning studies, where 3D volumetric data are analyzed through 2D slices~\cite{Young2024,Baheti2023,Wang2024}.
Let $t \in \{1,\dots,T\}$ denote discrete time indices with $T$ total timesteps.
As mentioned above, we construct temporal windows of fixed length $J$ to encode time-lagged temporal information.
Then, we create the input tensor to the model where each sample consists of $J$ consecutive spatial tensors.
The resulting spatiotemporal input tensor lies in
\(
\mathcal{X}_t \in \mathbb{R}^{J \times D \times H \times F}
\)
.
%
%Suppose we are capturing the behavior of the last~$\windows$ time units, which are used to make the time lagged input to the predictor.
%
%For each starting time $t$, we define the input sample
%\[
%\mathcal{X}_{t:t+J-1} = \{\mathcal{X}_t, \mathcal{X}_{t+1}, \ldots, \mathcal{X}_{t+J-1}\},
%\]
%where $t = 1, \dots, T-J+1$.
%
%
% We integrate the temporal dynamics in the time-l
%Let's consider time~$t$ indexed over a discrete set~$\tmp$ (e.g., a segment of integers) in our notation.
%
%
%The observations in a time window with~$T$ time units are collected in the sequence of tensors~$\mathcal{X}_{1:T}=\{\mathcal{X}_1,\ldots,\mathcal{X}_T\}$, where each tensor~$\mathcal{X}_i$ contains a time‑lag window of size $J$ and the spatial information.
%
%Then, each~$\mathcal{X}_i$ with the spatial-temporal information lies in~$\R^{\windows \times D\times H \times F}$.
%
%
%forming a temporal lag window analogous to the sliding‑window inputs commonly used in time‑series prediction.
%
%With regard to the spatial structure, the last~$\windows$ measurements can be represented as a tensor~$\mathcal{X} \in \R^{\windows\times D\times H}$, where~$\mathcal{X}$ stacks~$\windows$ consecutive 2D slices across time.
%
% Comment: we changed the type of problem, we don't predict the full tensor in the next time, we predict only part of the input tensor. This should be mention, to avoid confussions.
%
%
%The objective in a one-step ahead spatial-temporal modeling problem, is to predict a future data point given an input sequence.
%
%
After constructing all sliding windows and planar slices, we obtain a dataset of $N$ input-output pairs
\(
\{(\mathcal{X}_i, \mathcal{Y}_i)\}_{i=1}^{N},
\)
where each $\mathcal{X}_{i}$ contains $J$ consecutive timesteps and the associated spatial information, and $\mathcal{Y}_i$ is the corresponding next-step spatial field.
The objective in a one-step-ahead spatiotemporal modeling problem is to predict the future spatial field $\mathcal{Y}_{t+1}$ given the previous $J$ observations $\mathcal{X}_{t-J+1:t}$.
In our specific problem, the goal is to predict only the components associated with the 2D spatial field described by the IPF features.
The predictor is a convolutional recurrent neural architecture~$f(\cdot,\bm{\theta})$ parametrized by~$\bm{\theta}$.
%
%The optimal parameters $\bm{\theta}^*$ are obtained by minimizing the mean squared error.
%Our model predictor .
%As usual, we train the network over a set of $N$ input-output training samples consisting of sliding-window pairs
%
%$\{(\mathcal{X}_{i:i+T-1},\, \mathcal{Y}_{i+T})\}_{i=1}^{N}$, and the goal is to find an optimal set of weights $\bm{\theta}^*$ such that minimizes the global error
The optimal parameters $\bm{\theta}^*$ are obtained by minimizing the error function
\begin{equation}
\label{GlobalError}
\errorMSE=\frac{1}{NDHF}\sum_{i=1}^{N}
      \mathcal{L}\!\left(
          f(\mathcal{X}_i, \bm{\theta}),
          \,\mathcal{Y}_i\right),
\end{equation}
%
%\begin{equation}
%\label{loss}
%\bm{\theta}^*
%= \argmin_{\bm{\theta}}
%      \frac{1}{N}\sum_{i=1}^{N}
%      \mathcal{L}\!\left(
%          f(\mathcal{X}_{i:i+T-1}, \bm{\theta}),
%          \,\mathcal{Y}_{i+T}
%      \right),
%\end{equation}
where $\mathcal{L}(\cdot,\cdot)$ is the per-sample loss function that measures the distance between the target and the prediction. In our experimental results, we used the squared Frobenius norm~$\|\cdot\|_F^2$ as the loss function.
%
%{I should check if T is sued corrected later, also the sliding window. Yes please. T (is for slidding window), J (for the time-lags, info goes to the tensor at time t, but is going a short windows of the last three samples) and N (points used for training), we have those problematic ones.}
%
\subsection{Spatiotemporal prediction of image sequences using neural networks}
%
%\noindent\textbf{Convolutional Neural Networks (CNNs).}
%
%\msb{the first paragraph is redundant for this conference on cnn... can be removed till the reference younesi2024 i.e. ref13}
% CNNs are widely used for images and video classification, segmentation, spatial-field prediction, and other tasks involving spatially structured data.
%
% The core operation in CNNs is the convolution, which enables the extraction of local spatial features while exploiting parameter sharing to limit model complexity.
%
% In addition, there are two other relevant mechanisms that help reduce the overall model complexity and makes the learned representations more reliable: the pooling layers and the shared‑weight principle. 
%
%The pooling operation performs downsampling of the convolution layers and reduces the spatial dimensions of the feature maps~\cite{Lee18}. 
%
%The shared-weight principle was a key innovation with respect to multilayer perceptrons; it defines nonlinear transformations using the same parameters across many spatial locations, thereby reducing the dimensionality of the parameter space~\cite{Ott2020}.
%
CNNs are particularly suitable for high-dimensional imaging data where information is often encoded in local spatial structures~\cite{Younesi2024}.
On the other hand, recurrent neural architectures are dynamical systems with the ability of conveying information across time, as the information from the input data is stored in internal hidden states~\cite{Basterrech2023}.
%
%For this reason, recurrent networks are powerful to  model underlying temporal dependencies in sequential data~\cite{Schmidhuber2015}.
%
LSTM includes memory cells into its architecture, which distinguishes the model from a standard RNN.
Moreover, it was a major breakthrough in the architectural design of NNs as it helped mitigate the difficulties of training recurrent architectures~\cite{Schmidhuber2015}.
%
%In a LSTM network the internal gating mechanisms allow information to be selectively retained or discarded over time, enabling the representation of temporal correlations. 
%
%This structure effectively mitigates the vanishing-exploding gradient problem, enabling the network to retain temporal information~\cite{Hochreiter1997}.
%
A natural extension emerged in the literature with the aim of combining the beneficial properties of both CNN and LSTM families for solving visual time series prediction problems, including video activity recognition, video-based textual description, and seq-to-seq problems where sequences encode both spatial and temporal structures~\cite{Donahue2015}.
The main differences among models that combine the benefits of CNNs and recurrent mechanisms correspond to high‑level architectural design. 
Particularly, in how spatial operations (convolutional layers) are interconnected with temporal operations (gating mechanisms).
Some models use the descriptors that summarize the spatial feature maps before the temporal processing, such as LRCN~\cite{Donahue2015}; while other models preserve the full spatial information inside the recurrent mechanisms, enabling memory to evolve in both time and space. Examples of models of that type are as ConvLSTM~\cite{Shi2015} and PredRNN~\cite{Wang2017}.
For example, by stacking convolutional layers before the recurrent parts, operating them in parallel and merging their representations, or integrating spatial operations directly inside the recurrent cells.
To the best of our knowledge, LRCN is among the earliest methods that combines CNN and LSTM architectures~\cite{Donahue2015}. 
The LRCN model begins by applying a CNN to process the spatial features, and the CNN output is then fed into a cascade of LSTMs.
The CNN component receives the input features at time~$t$, while the stack of LSTM modules receive the spatial features at time~$t$ and the output of the stacked LSTMs from the time step~$t-1$.
In parallel to the introduction of LRCN, ConvLSTM was developed~\cite{Shi2015}.
The key innovation of the model is that it integrates the spatial location into the LSTM architecture.
Note that the standard LSTM processes the input features as independent vectors, without considering their spatial location~\cite{Wang2021}.
Contrarily, ConvLSTM performs convolution operations in the recurrent transitions of the LSTM architecture, i.e., in the computation of the gate mechanisms (input, forget and output gates) and in the transition that update the memory cell state and the hidden state.
As a consequence, the gating mechanisms also capture the spatial locations as inputs (for more details on the computation of the input‑to‑state and state‑to‑state transitions, see~\cite{Shi2015}).
PredRNN was developed as a variation of the ConvLSTM, as the authors identified specific drawbacks in the computation of the memory cells and in the training procedure of the ConvLSTM, which may affect the performance of the model in long-term memory tasks~\cite{Wang2021}.
The recurrent architecture includes an additional flow of information, consisting of the output of the stacked ConvLSTM modules at time~$t$, which is fed as input to the stacked ConvLSTM modules at time~$t+1$~\cite{Wang2017}.
PredRNN integrates an additional memory flow designed to preserve the long-term sequence information~\cite{Wang2021}.
%
%NO SPACE for it: \msb{(Maybe I will the ConvLSTM equations, in case of space.)}
%
%
%
%
%
%{Over the years, several variations have been developed on how to combine CNNs and LSTMs, including where convolutions are applied, how gating mechanisms are integrated, and how temporal recurrences are structured. We should cover the literature here describing quickly 4-5 models.}
%
%{This part we can write a bit, but it can be part of the introduction, jsut to mention some applicaiotns of NNs in microestructure evolution prediciton. Okay, so it shouldnt be that long? yes, you are right, just 4 5 sentences, also we can highlight the novelty of our paper  showing the lack of works. For that is better in the intro. okay!
%Literature review of similar problems in the last years.
%We should improve the bibtex , we need more references {To be done: students. I will put it in the intro later}\\

\section{Materials and methods}\label{sec:matandmet}
\noindent\textbf{Creation of a synthetic data for non-equilibrium rapid microstructure evolution.}
The synthetic learning dataset was generated through multiphysics simulations of the metal AM process using a FEM-PF framework, based on a modified version of JAX-PF, which is commonly used in the field~\cite{Hu2025GPU}.
 The synthetic dataset corresponded to a calibrated single-track simulations tracking the movement of a~ $80\,\mathrm{W}$ laser beam of~$50\,\mu\mathrm{m}$ beam radius traveling at ~$250\,\mathrm{mm/s}$ over an Inconel~625 baseplate.
We selected Inconel~625 due to its high strength and its resistance to high temperature gradients, making it a widely used material for complex AM applications, e.g., gas turbines, heat exchanges, etc.~\cite{Bayat2023}. 
The selected control parameters for the simulations fall within the defect-free, low porosity processing window for the Inconel~625~\cite{Bayat2023}.
Additional information regarding the data-generation procedure is available in the repository~\cite{LASERNetRepository}. 
%Note that the repository has been anonymized for the submission stage following the conference's double-blind review guidelines. 
%
%
%Mads, for some unknown reason I can't open the figure pipeline in drawio, open with balck boxes. Can you pls send me again? I will increase the fonts of the text inside.
% okay
% I can just try and do it now and upload a new one.
% thanks
%
% In case we don't have the description in time, I will add at the end of dataset description: For brevity, the full description of the simulation procedures used to create the synthetic dataset is provided in the GitHub repository ...

\noindent\textbf{Dataset description.}
The dimensions of the coordinate system are depth~$D=465$ ($x$-axis), height ~$H=47$ ($z$-axis), and width~$W=94$ ($y$-axis).
The temporal information consists of~$T=24$ time steps.
We evaluated $J \in \{2,3,4\}$ to assess the impact of window length.
Each input sample~$\mathcal{X}$ has $F=11$ channels corresponding to the nine IPF coordinates, the grain-origin index, and the temperature. 
The target~$\mathcal{Y}$ has $F=10$ channels, i.e. IPF coordinates and the grain-origin index,  without temperature.
Since we consider the $(x,z)$ planar slices, $N_{\perp}=94$ and the total number of samples in the dataset is
\(
N = N_J N_{\perp} = (T-J+1) N_{\perp}. %= 22 \times 94 = 2068.
\)
For example, with $J=3$, the number of temporal samples per slice is $N_J = T - J + 1 = 22$ and the total number of samples is~$N=2068$.

\noindent\textbf{Deep embedding of high-dimensional feature maps.}
To address the challenge of the large input dimensionality ($3 \times 465 \times 47 \times 11 = 721{,}485$ elements), we explored different architectural approaches to reduce spatial complexity before the temporal module.
Following the practice in~\cite{Peivaste2022,Wang2021}, we adopted a U-Net encoder-decoder architecture that projects high-dimensional spatial features into a lower-dimensional latent representation, enabling more effective temporal processing~\cite{Ronneberger2015}.
The encoder consists of three levels, we denote its depth by~$d$.
Each level is composed of two consecutive $3\times3$ convolutional blocks (DoubleConv)~\cite{Ronneberger2015} with ReLU activation function, followed by stride-2 max-pooling downsampling. 
Channel dimensions progress as $[32,64,128]$, with a symmetric decoder mirroring this structure using bilinear upsampling. 
To evaluate spatial compression trade-offs, we conducted experiments with variants of the depth of the encoder for the values~$d$ equal to 3 and 5.
The $d=3$ encoder reduces the input from $465 \times 47 \times 11$ per frame to approximately $58 \times 5 \times 128$, resulting in a dimensionality reduction of roughly $6.5\times$ per frame, making the computation more tractable.
%
%
%
% Mads: the weighted losss that you have used also belongs to the family of quadratic errors.

\noindent\textbf{Evaluation metrics.} We evaluated the deep models using the standard error presented in expression~(\ref{GlobalError}), which quantifies in a uniform manner pixel-wise prediction accuracy across all spatial locations and feature channels.
Moreover, we defined an additional physics-informed objective that weights the spatial points according to their temperature.
%MSE at~$\alpha_1\%$ and a physics-informed solidification-front loss at~$\alpha_2\%$.
%
%This weighted fitness is a physics-informed \msb{solidification-front} error that assigns different weights to points according to their temperature values.
%
This error assigns~$\alpha_1\%$ of the weights to points with temperature outside the critical temperature range, and~$\alpha_2\%$ of the weights to points with temperature within the critical temperature range.
The physics-informed error masks the critical phase transition region at temperatures between~$1500\,\mathrm{K}$ and~$1680\,\mathrm{K}$, where grain growth dynamics are most active~\cite{Zhang2024}.
We refer to this error as the physics-informed solidification-front error, and we define it as a weighted sum of the errors produced by the points in the {non-critical region (solid regions) and points in the critical region (composed mainly of solid-liquid transition and liquid regions)}.
Let us denote it by~$\errorSF$ and compute it using the expression \eqref{GlobalError}, evaluated only over the spatial points in the 2D slice that lie in the critical region.
More specifically, the tensors whose last temperature value belongs to the interval $1500\,\mathrm{K}$ to~$1680\,\mathrm{K}$.
%
%Let denote by~$\errorSF$ the error term computed using the error defined in expression \eqref{GlobalError}, but restricted to tensors whose last value of its temperature feature at each spatial point in the 2D slice lies in the critical region.
%
%
Conversely, the $\errorNonSF$  denotes the error term computed using only the input tensors that {do not belong to that critical region}. We define the global weighted error as
\begin{equation}
\label{SolidFrontLoss}
\errorWSF=\alpha_1\errorNonSF+\alpha_2\errorSF,
\end{equation}
%where
%\begin{equation}
%\label{ErrorNonSolidFront}
%\errorNonSF =
%....
%\frac{\alpha_1}{\lvert \solidfront^{c} \rvert {DHF}} \sum_{i=1}^{N}
%      \mathbf{1}_{\{\mathcal{X}_{i+T-1}\in\solidfront^{c}\}}
      %\chi_{\solidfront^{c}}\!\big(\mathcal{X}_{i+T-1}\big)
      %
%      \mathcal{L}\!\big(f(\mathcal{X}_{i:i+T-1},\bm{\theta}),\,\mathcal{Y}_{i+T}\big),
%\end{equation}
%and
%$\mathcal{I}_{\solidfront} \coloneqq \{\, i \in \{1,\dots,N\} : \mathcal{X}_{i+T-1} \in \solidfront \,\}$.
%\begin{equation}
%\label{ErrorSolidFront}
%\errorSF =
%...
%\frac{\alpha_2}{\lvert \solidfront \rvert {DHF}} \sum_{i=1}^{N}
%      \mathbf{1}_{\{\mathcal{X}_{i+T-1}\in\solidfront\}}
%      \mathcal{L}\!\big(f(\mathcal{X}_{i:i+T-1},\bm{\theta}),\,\mathcal{Y}_{i+T}\big),
%\end{equation}
where the factors~$\alpha_1$ and~$\alpha_2$ sum to~$1$.
In our experimental results, we assigned equal weights ($\alpha_1=0.5$ and ~$\alpha_2=0.5$)~\cite{Chou2025}, yet the error remains unbalanced because the critical region has fewer points than the non-critical region.

\begin{figure}
    \centering
    \fbox{
\includegraphics[width=0.97\linewidth]{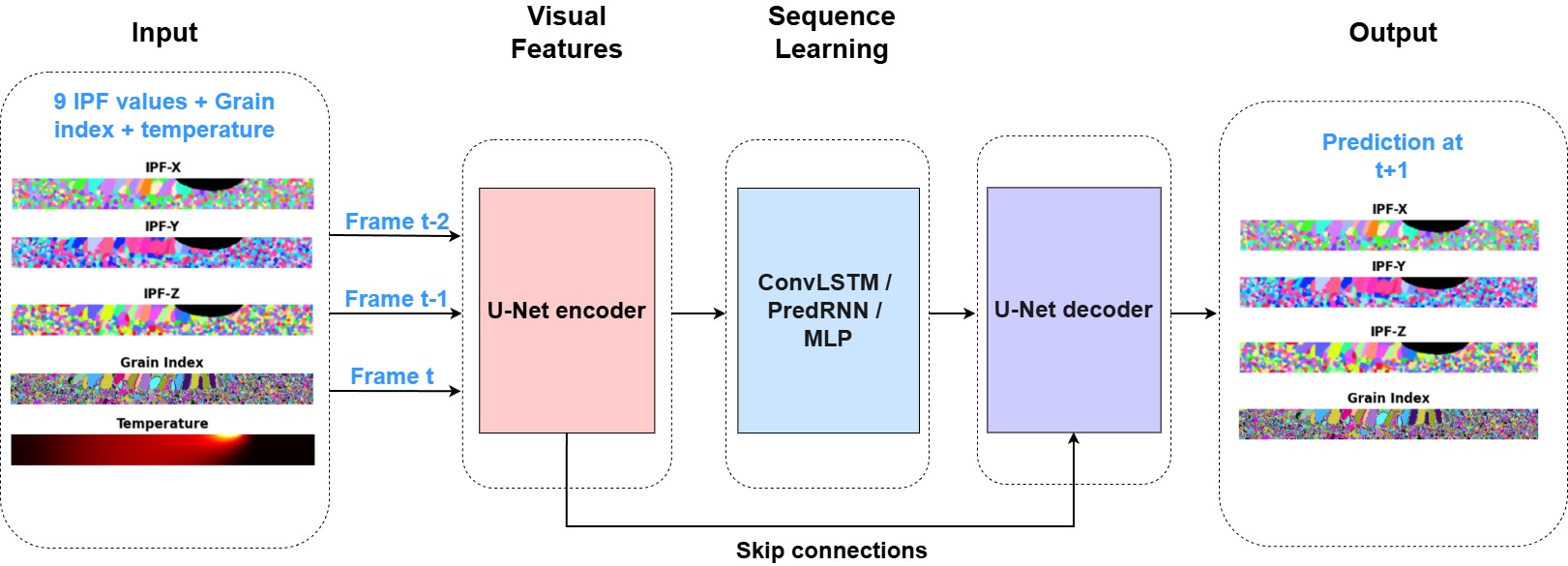}
    }
    \caption{Diagram of the proposed multi-stage spatiotemporal framework.}
    %  \msb{To upload the new figure made by Mads}.
    % it is already uploaded as `pipeline.jpg`
    \label{fig:pipeline}
\end{figure}

\noindent{\textbf{Model architectures.}}
We evaluated several multi-stage architectures to assess their predictive performance in capturing the underlying spatial-temporal dynamics of microstructure evolution.
The frameworks differ in whether they use convolutional encoder-decoder modules for spatial downsampling and in the type of {NN} blocks applied to the latent representation, ranging from MLPs to ConvLSTM and PredRNN.
A simplified diagram of the pipeline is depict in Figure~\ref{fig:pipeline}.
All architectures are optimized using an end-to-end training procedure~\cite{Prabhavalkar2024}, and the associated hyperparameters are provided in Table~\ref{tab:hyperparameters}.
%
%Table~\ref{tab:hyperparameters} lists the architectural hyperparameters used for each model. We standardized settings across architectures wherever possible, ensuring a fair comparison between methods.\\
%
\begin{description}
[leftmargin=0.25cm, labelindent=1cm]
    \item[$i)$]\noindent\textbf{Base-MLP.}
    A fully-connected baseline that flattens the input sequence into a vector and processes it through three MLP layers with dimensions [1024,512,256]. 
    This baseline model serves as a lower-bound, testing whether a model without spatial or temporal structure can solve the task.

    \item[$ii)$]\noindent\textbf{(U-Net)-MLP.}
    This architecture introduces spatial downsampling through U-Net-style convolutions. 
    The encoder compresses spatial features, which are then flattened and processed by a three-layer MLP [1024,512,256]. 
    The experiments using this pipeline also tests  whether spatial downsampling alone, without recurrent temporal modeling, improves performance.

    \item[$iii)$]\noindent\textbf{Base-ConvLSTM and Base-PredRNN.}
    These models apply a spatiotemporal module (ConvLSTM or PredRNN) directly to the raw input without any encoder-decoder downsampling. 
    To differentiate these experiments from other pipelines that also include spatiotemporal modules, we refer to these models as BaseConvLSTM and Base-PredRNN.
    With respect to the baseline procedure, they introduce temporal modeling, while preserving the original spatial dimensions.

    \item[$iv)$]\noindent\textbf{(U-Net)-ConvLSTM and (U-Net)-PredRNN.}
    The models first downsample the input using U-Net-style convolutions to reduce spatial dimensions. 
    In the case of (U-Net)-ConvLSTM, a ConvLSTM processes the latent representation, and a decoder reconstructs the full-resolution output.
    Similarly, in the (U-Net)-PredRNN model, the latent representation is processed by a PredRNN before it is decoded.  
    We evaluated two U-Net designs. Their channel configurations are summarized in Table~\ref{tab:hyperparameters}.
    % We experiment with encoder depths of $d=3$   (channels [32,64,128]) and $d=5$ (channels [32,64,128,256,256]) to evaluate the trade-off between spatial compression and information retention.
\end{description}
\noindent{\textbf{Training procedure.}}
%
%We address microstructure evolution prediction as a supervised one-step ahead forecasting problem. The models learn to map input sequences $\mathcal{X}_{t-J+1:t}$ to the next timestep $\mathcal{Y}_{t+1}$, where $J=3$ is the size of the temporal window.
%
% using a fixed dataset of $N=1880$ samples derived from FEM-PF simulations.
All training is performed offline with
mini-batches of size $B=16$, optimized with AdamW algorithm (learning rate $10^{-3}$, weight decay $10^{-4}$).
In addition, we use a \textit{CosineAnnealingWarmRestarts} learning rate scheduler with~$T_0=20$ and dropout ($0.1$)~\cite{Loshchilov2016}. 
Training runs for up to~$100$ epochs, using an early stopping criterion with a patience parameter of 15.
We use expression~(\ref{GlobalError}) as the primary objective function in the training process of all architectures. 
In addition, we also evaluate the (U-Net)-ConvLSTM and (U-Net)-PredRNN architectures using the weighted solidification-front error described in expression~(\ref{SolidFrontLoss}).
The learning dataset is partitioned into training~(50\%), validation~(25\%), and test~(25\%) sets. 
%%%%%%
%
We split the dataset by spatial regions, assigning  all samples from the same temporal sequence to the same subset. 
Therefore, as the input tensors have time-lagged information, this partitioning technique of the learning dataset avoids overlapping time steps across subsets and prevent data leakage between training and testing subsets.
We rescale every channel independently to~$[0,1]$ using training-set min-max values.
%,following standard practice~\cite{LeCun1998}.
%
The normalization statistics are computed only once on the training split, and they are reused for validation/test to avoid data leakage.

\noindent{\textbf{Data and code availability.}} In the interest of transparency and reproducibility, the data, code, and scripts developed and used in this work are provided through the repository~\cite{LASERNetRepository}.%\href{https://anonymous.4open.science/status/LASERNet-D6E2}{https://anonymous.4open.science/status/LASERNet-D6E2}. 
\begin{table*}[htbp]
    \centering
    \caption{
    Summary of the hyperparameters used in the evaluated model architectures. All models share the following parameters: batch size (16), learning rate ($1 \times 10^{-3}$), weight decay ($1 \times 10^{-4}$), AdamW training algorithm, dropout ($0.1$), early stopping (patience=15), maximum of epochs (100), and  CosineAnnealingWarmRestarts scheduler ($T_0=20$). The U-Net encoder-decoder uses kernel size 3 with stride 2.
    %Architecture hyperparameters. All models were trained with batch size 16, learning rate $1 \times 10^{-3}$, weight decay $1 \times 10^{-4}$, AdamW optimizer, CosineAnnealingWarmRestarts scheduler ($T_0=20$), and early stopping with patience 15 for a maximum of 100 epochs. For Base (no encoding), CNN ($d=5$), and CNN ($d=3$) models, we experiment with both ConvLSTM or PredRNN as the temporal module. $d$ denotes the depth of the CNN encoder/decoder.
    }
    \label{tab:hyperparameters}
    \small
    \resizebox{\linewidth}{!}{%
    \begin{tabular}{lccccc}
        \toprule
        Hyperparameter & Base-MLP & Base & (U-Net)-MLP ($d=5$) & U-Net ($d=5$) & U-Net ($d=3$) \\
        \midrule
        \multicolumn{6}{l}{\textit{Encoder/Decoder}} \\
        Hidden channels & -- & -- & [32,64,128,256,256] & [32, 64,128,256,256] & [32,64,128] \\
        %Kernel size & -- & -- & 3 & 3 & 3 \\
        %Stride & -- & -- & 2 & 2 & 2 \\
        \midrule
        \multicolumn{6}{l}{\textit{Temporal Module}} \\
        Type & MLP & ConvLSTM / PredRNN & MLP & ConvLSTM / PredRNN & ConvLSTM / PredRNN \\
        Hidden dimension & [1024,512,256] & 128 & [1024,512,256] & 128 & 128 \\
        Number of layers & 3 & 3 & 3 & 3 & 3 \\
        Kernel size & -- & 3 & -- & 3 & 3 \\
        %Dropout & 0.1 & 0.1 & 0.1 & 0.1 & 0.1 \\
        %Layer norm & -- & \checkmark & -- & \checkmark & \checkmark \\
        \bottomrule
    \end{tabular}
    }%
\end{table*}

%
%Regarding the evaluated architectures, including hyperparameters. Cite papers justifying the selection of the range of tested hyperparameters.
%
%\subsection{Computational details.}
%
\section{Experimental results}\label{sec:results}
\begin{table}[htbp]
    \centering
    \caption{
    Prediction accuracy of the models on the test dataset.
    Second column specifies the objective function used for the training.
    The next two columns show the $\errorMSE$ global error on the test set, and $\errorSF$ the error only computed for the solidification-front region (also on the test samples).
    Last column indicates the percentage increase in the error $\errorMSE$ relative to the best-performing model. 
    %\msb{$\errorMSE$} and $\errorSF$ are the error metrics computed on the test set, where $\errorSF$ only computes MSE in the solidification front region. 
    %Lower values indicate better performance. $\errorMSE$ Gain (\%) is the percentage increase in MSE relative to the best-performing model. 
    %
    %Base-ConvLSTM rows include variants with different sequence lengths ($J=2,3,4$), otherwise $J=3$ is used. $d$ denotes the depth of the CNN encoder/decoder.
    }
\label{tab:microstructure-results}
\resizebox{\linewidth}{!}{%
\begin{tabular}{lcccc}
\toprule \multirow{2}{*}{\centering Model} & \multirow{2}{*}{\makecell[c]{Training\\objective}} & \multicolumn{2}{c}{Test Error} & \multirow{2}{*}{\makecell[c]{$\errorMSE$\\Gain (\%)}} \\ \cmidrule(lr){3-4} & & $\errorMSE$ & $\errorSF$ & \\ \midrule
    %\multicolumn{5}{l}{\textit{MLP-based Models}} \\
    Base-MLP        & $\errorMSE$ & $3.58 \times 10^{-2}$ & $1.386 \times 10^{-1}$ & 1983.3 \\
    (U-Net)-MLP         & $\errorMSE$ & $3.134 \times 10^{-3}$ & $3.239 \times 10^{-2}$ & 82.3 \\
    \cmidrule{1-5}
    %\multicolumn{5}{l}{\textit{ConvLSTM-based Models}} \\
    Base-ConvLSTM ($J=3$)   & $\errorMSE$ & $1.844 \times 10^{-3}$ & $1.757 \times 10^{-2}$ & 7.3 \\
    Base-ConvLSTM ($J=2$)   & $\errorMSE$ & $1.876 \times 10^{-3}$ & $2.072 \times 10^{-2}$ & 9.1 \\
    Base-ConvLSTM ($J=4$)   & $\errorMSE$ & $2.036 \times 10^{-3}$ & $1.857 \times 10^{-2}$ & 18.5 \\
    (U-Net)-ConvLSTM ($d=5$)       & $\errorMSE$ & $2.061 \times 10^{-3}$ & $2.381 \times 10^{-2}$ & 19.9 \\
    %CNN-LSTM (Deep)       & $\lossWSF$ & $1.934 \times 10^{-3}$ & $2.341 \times 10^{-2}$ & 12.5 \\
    (U-Net)-ConvLSTM ($d=3$)      & $\errorMSE$ & $1.754 \times 10^{-3}$ & $2.076 \times 10^{-2}$ & 2.1 \\
    (U-Net)-ConvLSTM ($d=3$)      & $\errorWSF$ & $1.986 \times 10^{-3}$ & $1.892 \times 10^{-2}$ & 15.6 \\
    \cmidrule{1-5}
    %\multicolumn{5}{l}{\textit{PredRNN-based Models}} \\
    Base-PredRNN    & $\errorMSE$ & $2.571 \times 10^{-3}$ & $2.585 \times 10^{-2}$ & 49.6 \\
    (U-Net)-PredRNN ($d=5$)    & $\errorMSE$ & $2.284 \times 10^{-3}$ & $2.072 \times 10^{-2}$ & 32.9 \\
    %CNN-PredRNN (Deep)     & $\lossWSF$ & $2.068 \times 10^{-3}$ & $2.260 \times 10^{-2}$ & 20.3 \\
    (U-Net)-PredRNN ($d=3$) & $\errorMSE$ & $1.719 \times 10^{-3}$ & $1.959 \times 10^{-2}$ & 0.0 \\
    (U-Net)-PredRNN ($d=3$) & $\errorWSF$ & $1.901 \times 10^{-3}$ & $2.140 \times 10^{-2}$ & 10.6 \\
    \bottomrule
    \end{tabular}
    }
\end{table}

\begin{figure}
    \centering
    \fbox{
    \includegraphics[width=0.83\linewidth]{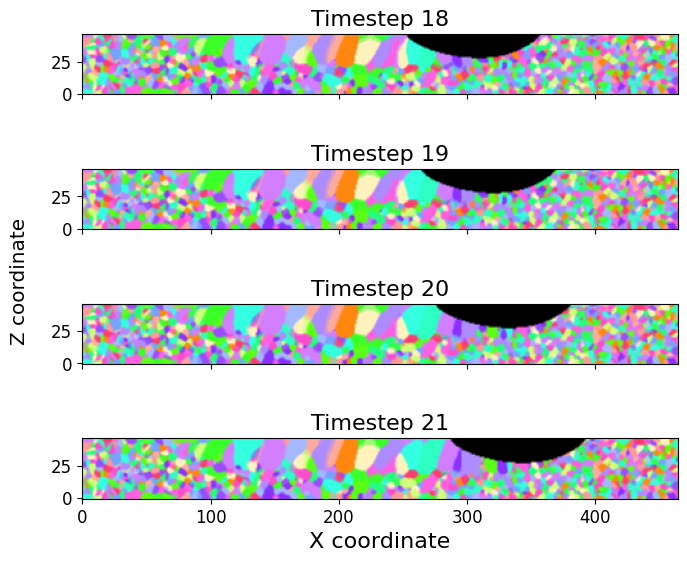}}
    \caption{Example of ground truth microstructure evolution. The figures corresponds to four consecutive timesteps ($t=18$ to $t=21$) for a $(x,z)$ cross section at $y$-index 47. 
    }
    %\caption{Ground truth microstructure evolution showing four consecutive timesteps ($t=18$ to $t=21$) for a representative $(x,z)$ cross-section at $y$-index 47. Each frame displays the IPF-X color map, where colors encode grain orientation relative to the laser scanning direction. The melt pool region and solidification front are visible as the laser traverses the material.}
    \label{fig:microstructure-evolution}
\end{figure}

\begin{figure}
    \centering
    \fbox{\includegraphics[width=0.83\linewidth]{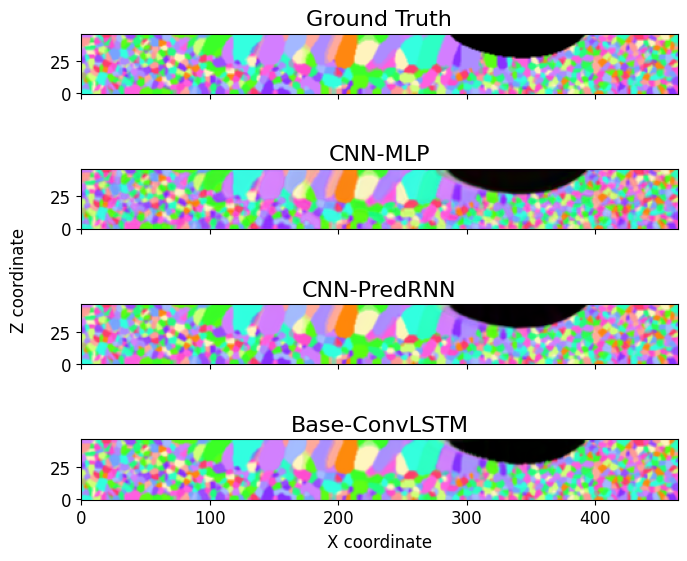}}
    \caption{Comparison of predicted microstructure (IPF-X) at $t=21$ for cross section $y$-index 47. 
    The visualizations show ground truth and predictions from three representative models: (U-Net)-MLP, (U-Net)-PredRNN (best global MSE), and Base-ConvLSTM (best solidification-front performance).
    }
    \label{fig:microstructure-prediction}
\end{figure}

\begin{figure}
    \centering
    \fbox{\includegraphics[width=0.83\linewidth]{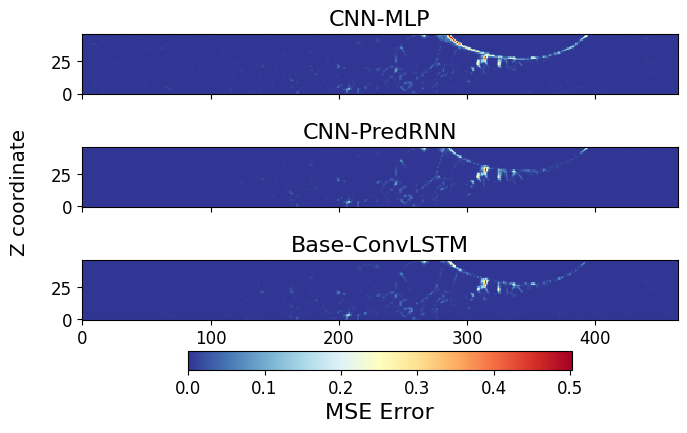}}
    \caption{Spatial distribution of  the predictive error at $t=21$ for cross section $y$-index 47.}
    \label{fig:mse-error}
\end{figure}

Table~\ref{tab:microstructure-results} summarizes the accuracy of the evaluated models using global and solidification-front error metrics for each model variant.
The reported  accuracy values corresponds only to predictions computed on the testing samples.
Encoder-based architectures with recurrent cores ((U-Net)-ConvLSTM and (U-Net)-PredRNN) achieve the lowest global $\errorMSE$, with (U-Net)-PredRNN lower test error compared to (U-Net)-ConvLSTM. 
The solidification-front metric shows mixed results, with no clear improvement across architectures, suggesting that predicting microstructure accurately in the critical phase-transition region remains challenging.
All models substantially outperform the Base-MLP baseline, confirming that spatial and temporal modeling matters for the microstructure prediction task.
The relevance of the downsampling is further shown by the fact that (U-Net)-MLP significantly outperforms Base-MLP despite lacking explicit temporal modeling. This result indicates that feature map reduction of the input data can significantly improve predictive accuracy. 
Encoder depth $d=5$ results in a lower performance compared to $d=3$, suggesting that excessive downsampling can remove important short-range spatiotemporal correlations.
%
%Temporal window length~$J \in \{2,3,4\}$ shows minimal effect, confirming that the prediction task is primarily spatial rather than temporal.
The sensitive analysis regarding the temporal window length~$J$ shows that its value has a minimal effect in the model accuracy.
Figures~\ref{fig:microstructure-evolution}–\ref{fig:mse-error} visualize predictions from three representative models on a test sample at $y$-index~$47$, timestep~$21$. 
%
%%%%%%%
Figure~\ref{fig:microstructure-evolution} depicts ground truth grain evolution. 
The four surface visualizations in Figure~\ref{fig:microstructure-evolution} show how the melt pool slightly moves according to the laser scans, and how the grains shape varies mainly near the melt pool regions. 
The melt pool region and solidification front are visible as the laser traverses the material.
Each frame displays the IPF-X color map, where colors encode grain orientation relative to the laser scanning direction. 
%%%%%%%%
%{Please check if the png are the correct ones, the figures with predictions look really similar.}
Figure~\ref{fig:microstructure-prediction} compares predictions from (U-Net)-MLP, (U-Net)-PredRNN (best global $\errorMSE$), and Base-ConvLSTM (best $\errorSF$).
All models capture the overall grain structure, with differences concentrated near regions of high thermal gradients. 
%All models capture the overall 
%%%%%%%%%
To provide a more detailed visual analysis, Figure~\ref{fig:mse-error} maps spatial error.
%showing that prediction errors concentrate near the melt pool region.
Error maps reveal that prediction errors concentrate along grain boundaries and near the melt pool boundaries where thermal gradients are steepest. 
The (U-Net)-MLP pipeline has the highest overall error.
The (U-Net)-PredRNN model shows lower overall error magnitude, while Base-ConvLSTM has lower error in the solidification-front region despite higher global error. 
%
%
%
%particularly grain boundaries and the melt pool edge, as expected from the physics of solidification.
%


\section{Discussion}\label{sec:discussion}
\noindent\textbf{Impact of U-Net style encoder--decoder.} 
Encoder-decoder architectures combined with recurrent cores outperform purely convolutional or MLP baselines.
Encoders stabilize training by downsampling dimensionality, while shallower variants preserve better spatial detail. Error maps align well with IPF-X visualizations, showing that mis-predictions cluster in regions where the texture changes rapidly along the scan direction.

\noindent\textbf{Challenging predictive spatial regions.}
Across all models, prediction errors are higher near melt pool edges and high-gradient regions, consistent with the temperature-driven solidification band. As it was shown in Figure~\ref{fig:mse-error}, which depicts the predictive error at each spatial location.
%
% non-equilibrium rapid microstructure evolution

\noindent\textbf{Temporal window length and architecture selection.}
The temporal window length $J$ determines what order of dynamics the model can learn. With $J=2$, two frames capture first-order trends (velocity); with $J=3$, second-order differences are available (acceleration). In our experiments, Base-ConvLSTM shows nearly identical performance across $J \in \{2,3,4\}$ (Table~\ref{tab:microstructure-results}). 
The small difference reveals that the task is dominated by spatial pattern prediction rather than temporal evolution.
Physically, the laser scans at near-constant speed with minimal acceleration, so higher-order temporal information provides limited additional learning signal. Consequently, $J=3$ offers a good trade-off between temporal modeling and computational cost.

\noindent\textbf{Comparisons between the recurrent architectures.} ConvLSTM and PredRNN, despite their architectural differences, achieve comparable final accuracy. PredRNN's unified spatiotemporal memory is designed for long-term temporal dependencies~\cite{Wang2021}. However, as experimental results indicate, the problem tackled in this work may not require such capacity. 
ConvLSTM's simpler local recurrences prove sufficient for tracking grain growth dynamics within the solidification front. 
For this spatiotemporal application, simpler models achieve equivalent accuracy with better computational efficiency and interpretability.

\noindent\textbf{Limitations.}
We distinguish two types of limitations in the proposed framework: limitations  arising from the simulation, domain-specific data, and limitations inherent to the adopted machine learning approach.
i) Domain-driven limitations. The results relies on simulated FEM-PF data and a single scanning setup. Therefore, the models may not transfer directly to different material alloys, process parameters, or experimental EBSD measurements without additional calibration.
The surrogate model should be retrained when new data are generated to simulate the behavior of different polycrystalline materials. 
%of the hyperparameters of the surrogate model. 
%
ii) Methodological limitations. Even if it is a common practice, to reduce the 3D volume to 2D slices, such simplification may result in missing grain evolution driven by out-of-plane effects.
%We also reduce the 3D volume to $(x,z)$ slices and treat slices as independent, which ignores through-thickness interactions and could miss grain evolution driven by out-of-plane effects.
%
The framework has parameters that should be adjusted for each specific polycrystalline material, e.g, the temperature interval used to define the critical region.
The models are trained for one-step prediction with short temporal windows. Therefore, the same architectures may not generalize to long-horizon rollouts, particularly near the solidification front where gradients are steep, errors can accumulate and the underlying physical phenomena may exhibit drifts.
%
%Lastly, the weighted solidification-front loss depends on a fixed temperature range, where different materials or thermal histories would require re-tuning this thresholding to remain meaningful.
%
%
%
%\begin{itemize}
    %\item Observations from experiments.... the probelmatic regions are the edges.....
%    \item ConvLSTM vs PredRNN....
%    \item generalizerability
%   \item model limitations
%    \item encoder depth
%    \item 3D
%
%\end{itemize}

\section{Conclusions and future work}\label{sec:conclusions}
In this paper, we address the problem of predicting next-step microstructure evolution in metal AM by using recurrent neural architectures as surrogate models for high-dimensional spatiotemporal data. 
By developing a multi-stage framework combining convolutional encoders with recurrent architectures such as ConvLSTM and PredRNN, we investigated how spatial compression and temporal modeling 
capture the underlying physical dynamics of the microstructure evolution.
%
%contribute to accurate prediction of microstructure dynamics represented through IPF maps.
%
%~\\
The results are promising. They show that recurrent architectures that combine spatial downsampling (U-Net) with spatiotemporal modeling using both gating mechanism and convolutions (ConvLSTM and PredRNN) can accurately predict short-term microstructure evolution. 
%
%(U-Net)-ConvLSTM showed slightly better results, also it is more efficient as the model has a lower number of parameters. 
%
They also indicate that this type of modeling outperforms pipelines without recurrences. 
%
%The experiments show that modeling spatiotemporal dependencies improves prediction accuracy compared to non-recurrent or purely convolutional baselines. 
%

As future work, we plan to include additional material features into the model, to simulate multiple alloy types and to cover a wider range of process parameters. 
%
%In addition, we aim to develop a more universal predictor, independent of the specific starting microstructure. 
%
Furthermore, a natural direction is to extend this work by by developing a recurrent neural architectures to predict microstructure evolution directly on 3D volume data.

\subsection*{Acknowledgments} 

This work was supported by funding from Horizon Europe, the European Union’s Framework Programme for Research, and Innovation, under Grant Agreement No. 101138859 (DILAPRO). 
%
%\msb{The authors would like to acknowledge the contributions of Ong Jing Wei, Andreas Wendelboe, and Buster Bøgild Nielsen, whose work during the early stages of this project provided valuable insights and helped lay the foundation for the research presented in this paper. Their contributions were made within the framework of the   DTU course 02456 Deep Learning (2025).}

\bibliographystyle{splncs04}
\bibliography{References}
\end{document}